\documentclass[runningheads]{llncs}
\usepackage[T1]{fontenc}
\usepackage{graphicx}
\usepackage{placeins}
\usepackage{capt-of}
\begin{document}
\title{Learning-Based Adaptive Use of Appearance Features for Efficient Multi-Object Tracking}
\titlerunning{Learning-Based Adaptive Use of Appearance Features for Efficient MOT}

\author{Koki Kanazawa\inst{1}\orcidID{0009-0005-9247-5509} \and
Takumi Muto\inst{2}\orcidID{0009-0001-4071-5110} \and
Shuhei Tarashima\inst{3}\orcidID{0009-0007-6022-2560} \and
Toru Abe\inst{4}\orcidID{0000-0002-3786-0122}}
\authorrunning{K. Kanazawa et al.}
\institute{Graduate School of Information Sciences, Tohoku University, Sendai, Japan\\
\email{kanazawa.koki.r1@dc.tohoku.ac.jp} \and
Department of Electrical, Information and Physics Engineering, Tohoku University, Sendai, Japan\\
\email{muto.takumi.t3@dc.tohoku.ac.jp} \and
NTT DOCOMO BUSINESS, Inc., Tokyo, Japan\\
\email{tarashima@acm.org} \and
Cyberscience Center, Tohoku University, Sendai, Japan\\
\email{beto@tohoku.ac.jp}
}
\maketitle              %
\begin{abstract}
In Multi-Object Tracking (MOT) employing a Tracking-by-Detection paradigm, using the appearance features of objects as well as their geometric features enables accurate association of objects across frames.
However, using appearance features is computationally expensive, which slows down processing. 
To address this issue, we propose a method to improve the efficiency of MOT by adaptively using appearance features only when necessary.
Unlike the existing approach that relies on hand-crafted selection rules, our method employs a discriminative model that predicts the necessity of appearance features based on multiple object states.
To train this model, we introduce an automated data construction scheme that labels training samples by comparing tracking results with and without appearance features.
We implement this model using a lightweight supervised decision tree, which effectively suppresses unnecessary computation related to appearance feature extraction.
Experimental results show that our method accelerates MOT by 13\% on MOT17 and by 109\% on MOT20, while maintaining tracking accuracy comparable to or better than the existing method.

\end{abstract}
\section{Introduction}
\label{sec:intro}

Multi-Object Tracking (MOT) in videos is a crucial task for many applications, such as autonomous driving, where both tracking accuracy and processing speed are essential~\cite{Guo2022}. 
The dominant approach in MOT is Tracking-by-Detection (TBD), which splits the problem into object detection in each frame and data association across frames.
Despite the recent rise of Transformer-based end-to-end approaches~\cite{motip,motrv3}, TBD remains superior in terms of tracking accuracy on pedestrian tracking datasets like MOT17~\cite{advzemovic2026deep,li2025review}.
In TBD-based methods, while geometric features are commonly used for association, many methods additionally incorporate appearance features to improve association accuracy. 
However, since extracting appearance features often necessitates a deep learning-based re-identification (Re-ID) model in addition to the object detector, it is computationally expensive, which slows down the overall processing.
To address this limitation, some methods integrate detection and Re-ID into a unified model~\cite{yolo11jde,jde,fairmot}, thereby reducing computational overhead.
Nevertheless, these approaches frequently lead to suboptimal accuracy because of the conflict between the detection and Re-ID tasks.
Alternatively, the existing method~\cite{Bayar2024} decouples the detection and Re-ID models, addressing the computational overhead by adaptively extracting appearance features via hand-crafted rules.
While effective, this heuristic strategy suffers from three main drawbacks.
First, it overlooks several object states that could be useful for determining the necessity of appearance features, such as detection reliability.
Second, even when additional object states are considered, designing effective rules to integrate them becomes cumbersome and labor-intensive.
Third, it lacks explicit parameters for monotonic control over the frequency of appearance feature extraction, making it difficult to optimize the speed--accuracy trade-off for a given environment.

These observations motivate us to propose a novel method for the adaptive use of appearance features, employing a supervised discriminative model to determine their necessity.
By integrating various object states into a single score that quantifies this necessity, our method eliminates manual rule designing and enables monotonic control over extraction frequency via a single threshold adjustment.
To train this model, we introduce an automated training data construction scheme that identifies objects for which appearance features contribute to correct association by comparing tracking results with and without their use.
We instantiate our approach with LightGBM~\cite{Ke2017} as a lightweight discriminative model and Deep OC-SORT~\cite{Maggiolino2023} as the base tracker.
Experiments on the MOT17 and MOT20 datasets demonstrate that our method accelerates MOT by 13\% and by 109\%, respectively, while achieving accuracy comparable to or better than the existing method~\cite{Bayar2024}.
We also confirm that our approach enables monotonic control over the frequency of their extraction, facilitating a more flexible optimization of the speed--accuracy trade-off.

\section{Related Work}
\label{sec:related}

\subsection{Association via Geometric and Appearance Features}
\label{ssec:association}

In TBD, detections (bounding boxes) in the current frame are associated with tracklets (objects tracked up to the previous frame) based on their similarity.
To quantify this similarity, the Intersection over Union (IoU) between detections and the predicted positions of tracklets is typically employed~\cite{Bewley2016,hashempoor2025fasttracker,zhang2022bytetrack}. 
While this geometric feature-based approach is computationally efficient, it often fails to achieve reliable association in challenging cases, such as occlusion and non-linear motion. 
The method in~\cite{Cao2023} additionally uses motion direction consistency, though similar limitations remain in difficult scenarios.
To overcome the limitations of geometric features, many methods employ appearance features extracted by Re-ID models~\cite{aharon2022bot,Du2023,Maggiolino2023,Wojke2017}. 
For example, Deep OC-SORT~\cite{Maggiolino2023} linearly combines geometric and appearance similarities for association.
Although appearance features can improve MOT performance, the necessity of an independent Re-ID network for their extraction introduces a non-negligible computational overhead, leading to reduced throughput. 
Seeking to overcome this limitation, Joint Detection and Embedding (JDE) approaches~\cite{yolo11jde,jde,fairmot} share a common backbone for detection and Re-ID, enabling appearance feature extraction with minimal additional cost. 
However, such shared architectures frequently result in diminished tracking accuracy due to the competition between these two distinct tasks.

\subsection{Adaptive Use of Appearance Features}
\label{ssec:selective}

To reduce the computational overhead of appearance feature extraction in the decoupled detection and Re-ID approach, the method in~\cite{Bayar2024} employs appearance features only when they are likely to be effective.
Specifically, appearance feature extraction for a detection $D_i$ is skipped if there is exactly one tracklet $T_j$ whose IoU with $D_i$ exceeds a threshold and whose aspect ratio similarity with $D_i$ is also above a threshold.
While this rule-based approach improves efficiency, it overlooks several object states, such as detection reliability, that could be effective cues to determine the necessity of appearance features.
In addition, designing hand-crafted integration rules becomes cumbersome and labor-intensive as more object states are incorporated.
Furthermore, the lack of a monotonic relationship between the IoU threshold and the frequency of appearance feature extraction (see Figs.~\ref{fig:mot17_result} and~\ref{fig:mot20_result}) makes it difficult to optimize the speed--accuracy trade-off.
To address these limitations, our method employs a model that estimates a necessity score for appearance features based on various object states, enabling intuitive and flexible control over the trade-off.

\section{Proposed Method}
\label{sec:proposed}
We propose a method that adopts a decoupled architecture for object detection and Re-ID, achieving high-speed processing by adaptively identifying situations where appearance features are necessary and limiting their extraction accordingly.

\subsection{Overview of the Proposed Method}
\begin{figure}
  \centering
  \includegraphics[width=0.7\textwidth]{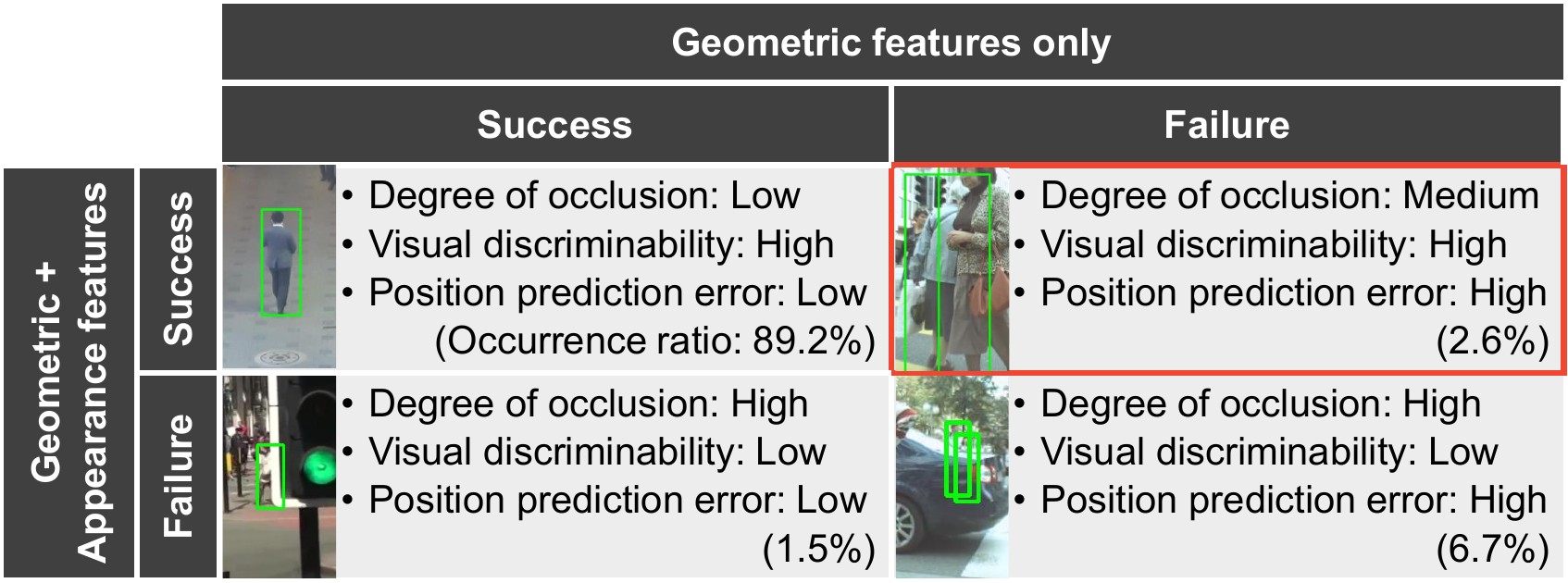}
  \caption{
    Comparison of association success and failure cases with and without appearance features.
    The data is obtained from MOT17 subset (the training data used in Section~\ref{sec:exp}).
  }
  \label{fig:matrix}
\end{figure}

To investigate the situations where appearance features are truly necessary for correct association, we compared tracking results with and without their use.
Figure~\ref{fig:matrix} categorizes the success and failure cases of association under both conditions.
These results show that some objects can be correctly associated only when appearance features are used, particularly in cases of medium occlusion, high visual discriminability, or high position prediction errors (red-framed area in Fig.~\ref{fig:matrix}). 
If such cases can be successfully identified, tracking accuracy can be preserved even when appearance feature extraction is omitted for the remaining cases.

\begin{figure}
  \centering
  \includegraphics[width=0.7\textwidth]{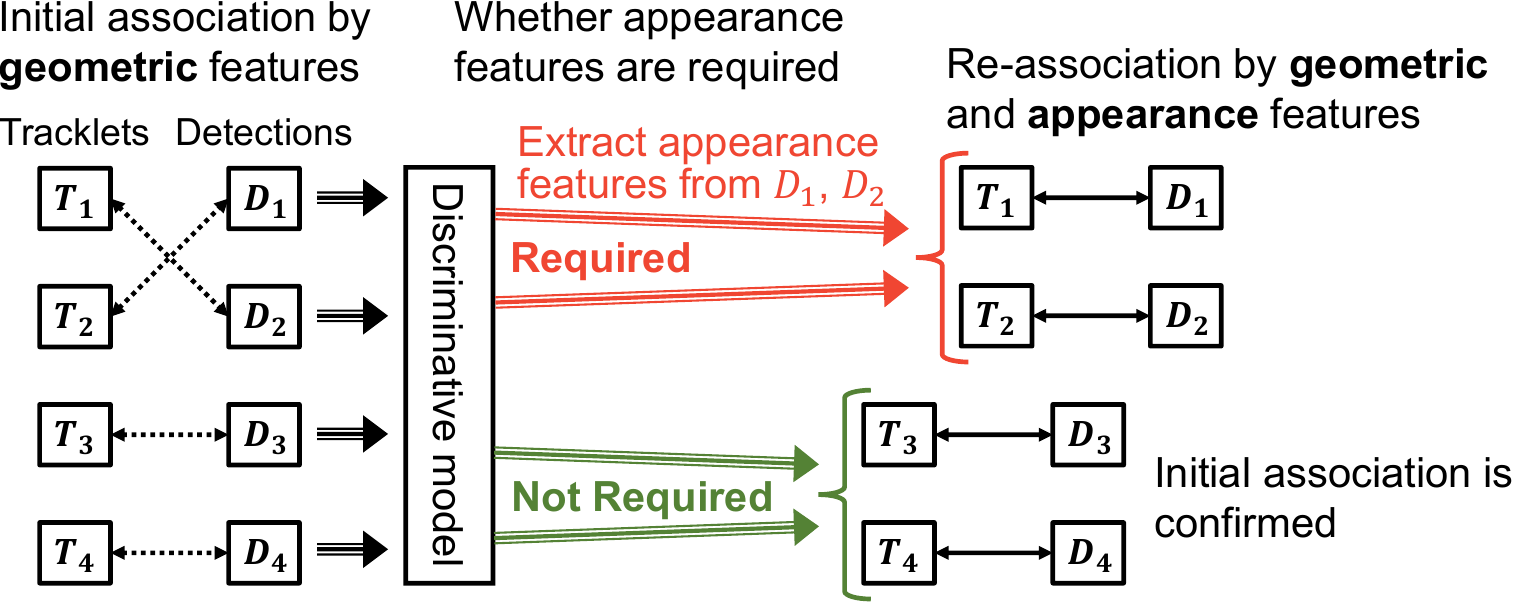}
  \caption{
    Overview of the proposed association process based on the adaptive use of appearance features.
  }
  \label{fig:association}
\end{figure}

Our method employs a discriminative model to identify objects that require appearance features for accurate association.
Unlike typical TBD-based trackers using appearance features, our approach first performs an initial association using only geometric features between detections and tracklets, as illustrated in Fig.~\ref{fig:association}. 
For each associated pair, the discriminative model estimates a necessity score (0--1) for appearance features.
If this score exceeds a threshold, or if an object remains unassociated, appearance features are extracted for re-association based on both geometric and appearance features.
Otherwise, the initial association is confirmed, thereby skipping redundant appearance feature extraction.

\subsection{Input Variables for the Discriminative Model}
\label{ssec:variables}

\begin{figure}
  \centering
  \includegraphics[width=0.5\textwidth]{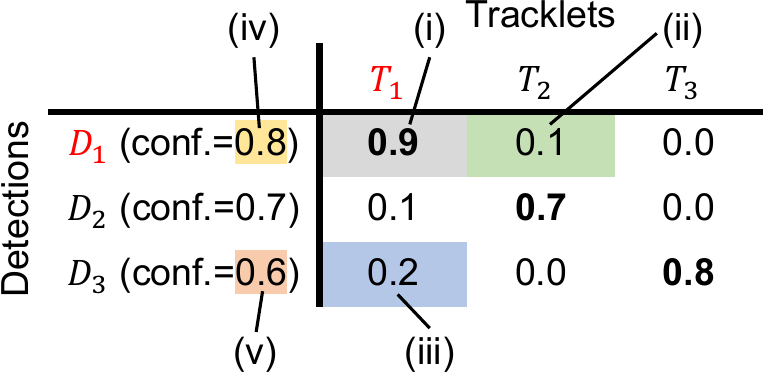}
  \caption{
    Example of object states (i)--(v) obtained from geometric-based
    association. For the $D_1$--$T_1$ pair, similarity (i), competing
    similarities from $T_2$ (ii) and $D_3$ (iii), and detection confidence
    scores of $D_1$ (iv) and $D_3$ (v) are used to estimate the necessity
    of appearance features.
  }
  \label{fig:variables}
\end{figure}

Based on the initial geometric association, the necessity of re-association with appearance features is estimated for each matched pair $(D_i, T_j)$.
To perform this estimation, we first identify the most competitive alternatives for both $D_i$ and $T_j$: $T_k$ is the tracklet with the highest similarity to $D_i$ (excluding $T_j$), while $D_l$ is the detection with the highest similarity to $T_j$ (excluding $D_i$).
The discriminative model estimates the necessity of appearance features based on object-state variables related to $D_i$, $T_j$, $T_k$, and $D_l$.
As shown in Figs.~\ref{fig:variables} and~\ref{fig:track_iou_max}, six variables are employed, consisting of three related to the geometric relationship between detections and tracklets, two related to detection reliability, and one related to the predictive geometric relationship between tracklets.

\subsubsection{Geometric Relationship Between Tracklets and Detections}
To evaluate the position prediction errors and geometric competition, we use the geometric similarity between: (i) $D_i$ and $T_j$, (ii) $D_i$ and $T_k$, and (iii) $D_l$ and $T_j$.
A low value in (i) suggests position prediction errors for $T_j$, which can be addressed by incorporating appearance features. 
Low values in (ii) and (iii) indicate little geometric competition, making appearance features unnecessary.
Conversely, high values in (ii) or (iii) indicate geometric competition from nearby objects, where appearance features are effective unless the overlap is so severe that appearance cues become unreliable.

\subsubsection{Detection Reliability}
To capture the reliability of detections, confidence scores of (iv) $D_i$ and (v) $D_l$ are used. 
A low confidence score for a detection often stems from poor visibility, making its appearance features unreliable for association.
The relationship among (iii), (iv), and (v) further helps identify occlusion.
For example, when $D_l$ has higher confidence than $D_i$ and (iii) suggests a large overlap between them, $D_i$ is likely mostly occluded by $D_l$.
In such cases, the appearance features of $D_i$ become unreliable for association.

\subsubsection{Predictive Geometric Relationship Between Tracklets}
\begin{figure}
  \centering
  \includegraphics[width=0.5\textwidth]{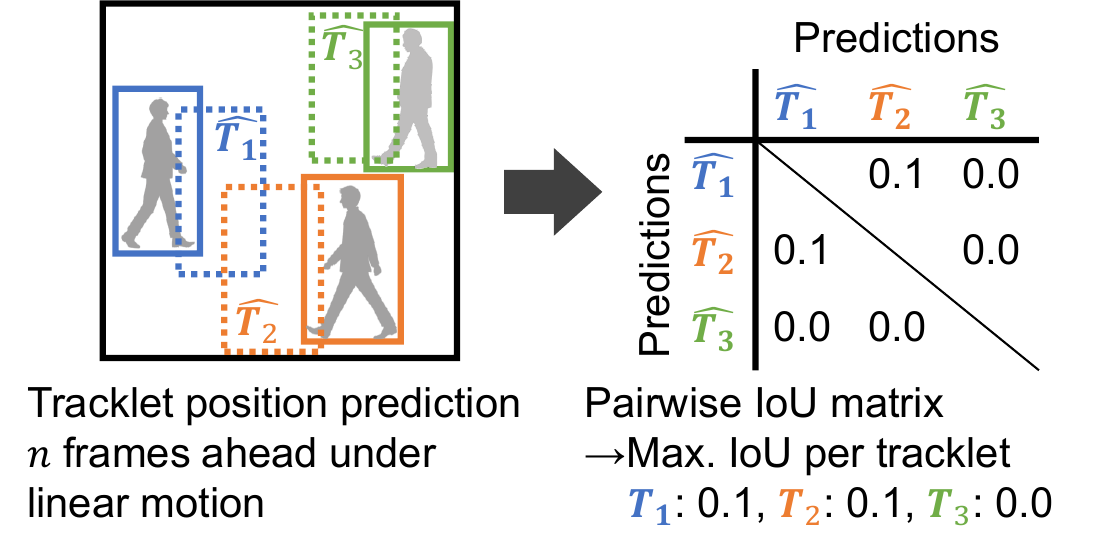}
  \caption{
    Example of object state (vi): the predictive geometric relationship between tracklets.
  }
  \label{fig:track_iou_max}
\end{figure}

To facilitate appearance feature extraction before occlusion becomes severe, we use (vi) the maximum IoU between $T_j$ and all other tracklets, predicted $n$ frames ahead, as shown in Fig.~\ref{fig:track_iou_max}.
This metric captures potential future occlusion and is designed to trigger appearance feature extraction in advance, while objects are still clearly visible, helping maintain correct identities as they begin to occlude each other in later frames.

\subsection{Data Collection for Training the Discriminative Model}
\label{ssec:training}

The training data for the discriminative model is constructed by comparing MOT results obtained with and without appearance features. 
Notice that this approach is fully automatic and does not require any additional manual annotation beyond the MOT ground truth (GT).

\begin{figure}
  \centering
  \includegraphics[width=0.7\textwidth]{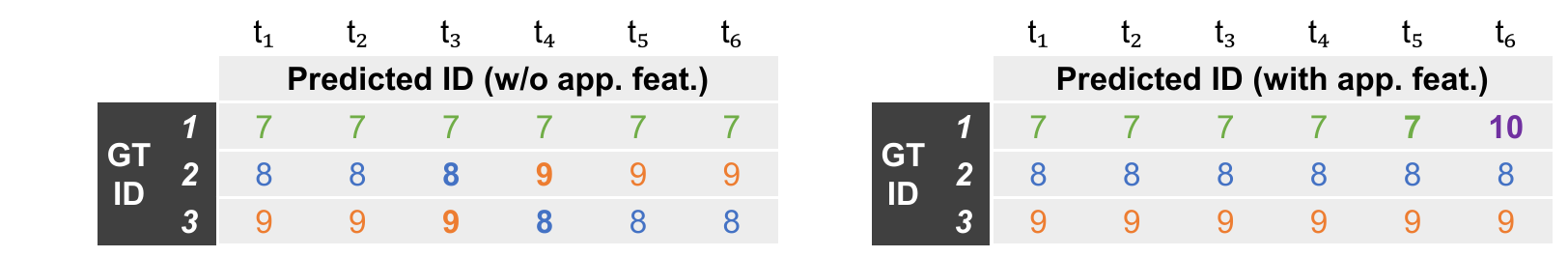}
  \\
  (a) GT--predicted ID correspondence for each method.

  \medskip
  
  \includegraphics[width=0.7\textwidth]{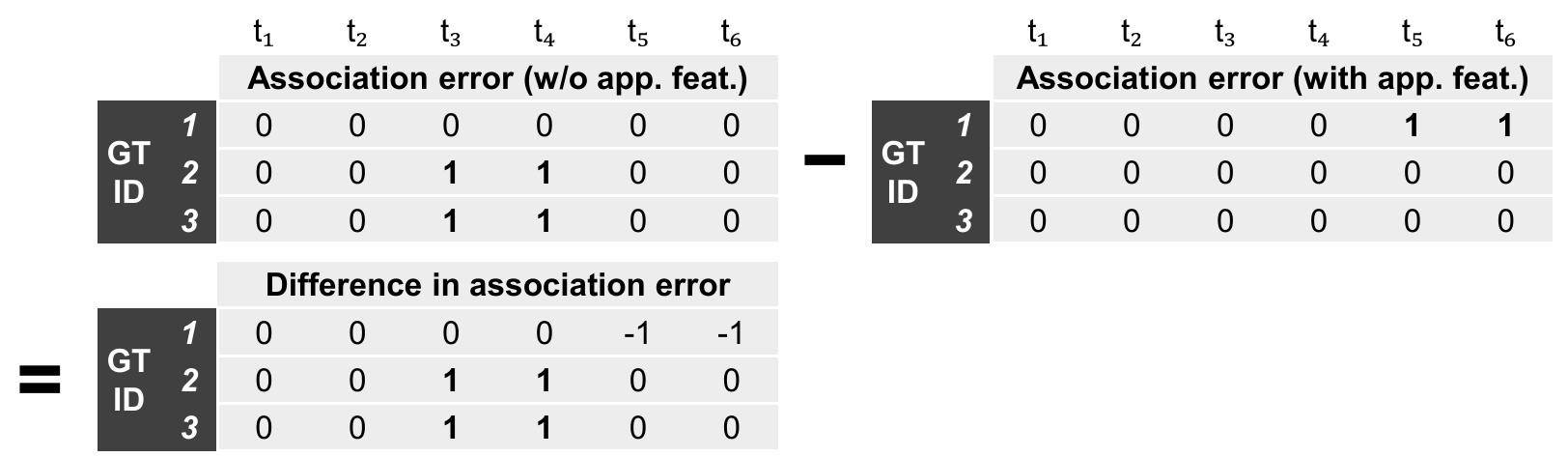}
  \\
  (b) Binarized association errors and their differences.
  
  \medskip
  
  \includegraphics[width=0.7\textwidth]{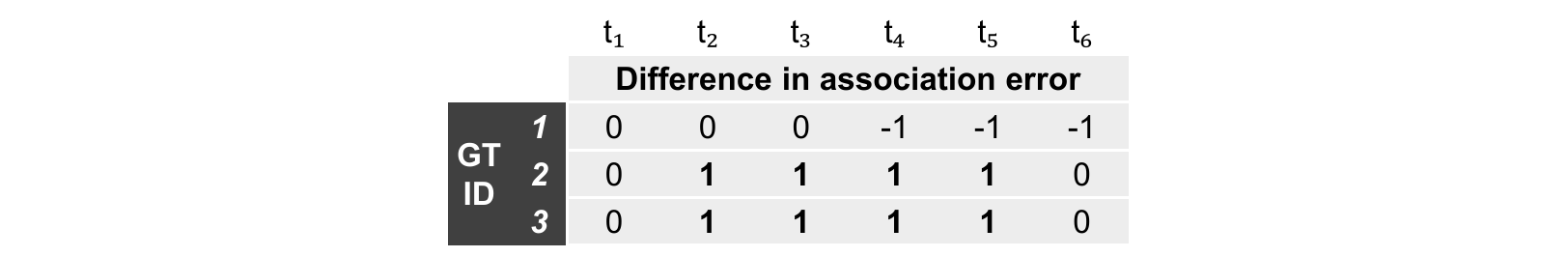}
  \\
  (c) Temporal expansion of association error differences.
  \caption{
    Overview of the labeling process based on association error differences.
  }
  \label{fig:id_map}
\end{figure}

First, we establish mappings between GT object IDs and the predicted object IDs obtained from MOT results with and without appearance features (Fig.~\ref{fig:id_map}~(a)).
These mappings are binarized, where a value of 1 represents an association error (frames immediately before and after
an ID change) and 0 represents a correct association.
To identify the effect of appearance features, we compute the difference between the two binarized sequences (Fig.~\ref{fig:id_map}~(b)).
In this sequence, 1 indicates errors that occur only when appearance features are not used, meaning that appearance features are necessary for those objects.
In contrast, $-1$ represents errors introduced only when appearance features are used, and 0 indicates identical results.

However, when objects heavily overlap, the correspondence between GT IDs and predicted IDs can become ambiguous, making it difficult to identify the exact frame where an association error occurs.
To account for this temporal ambiguity, we apply a convolution filter that outputs the sign of the sum over a local window, so that several frames around an error point are treated as a single error region (Fig.~\ref{fig:id_map}~(c)).

Finally, by mapping all $-1$ values to 0, we obtain binary labels: 1 (appearance features required) and 0 (appearance features not required).
These labels are assigned to the detections associated with the corresponding tracklets.
The final training data is constructed by running the tracker while using appearance features according to these labels.
During this process, pairs of input variables representing object states and their corresponding labels are collected to train the discriminative model.

\section{Experiments}
\label{sec:exp}

To evaluate the effectiveness of the proposed method, experiments were conducted using pedestrian tracking datasets.

\subsection{Datasets and Evaluation Metrics}
\label{ssec:datasets}

The experiments were conducted on the MOT17~\cite{dendorfer2021motchallenge} and MOT20~\cite{Dendorfer2020} pedestrian tracking datasets using the split protocol from~\cite{zhang2022bytetrack,CenterTrack}. 
The first half of each MOT17 training sequence was used to train the proposed discriminative model. 
We ran the tracker on these sequences and collected training data (a total of 50,395 valid samples) for the proposed model, as described in Section~\ref{ssec:training}.
The second halves of the MOT17 and MOT20 training sequences were used for evaluation.

As evaluation metrics, we used HOTA~\cite{Luiten2021} for comprehensive tracking quality, DetA for detection accuracy, AssA and IDF1~\cite{ristani2016performance} for association accuracy, and MOTA~\cite{MOTA} for overall detection and tracking performance.
To evaluate MOT efficiency, we measured the percentage of detections with extraction (PDE)~\cite{Bayar2024}, which represents the ratio of detections for which appearance features are extracted, as well as frames per second (FPS) as the processing speed including the time for object detection.
Furthermore, for methods in which the PDE can be varied by changing a threshold, we adjusted the PDE via the threshold and measured the corresponding metrics.
For HOTA, the average value $\mathrm{HOTA}_{\mathrm{avg}}$ was computed over the range in which the PDE was varied.

\subsection{Implementation}
\label{ssec:implementation}

Deep OC-SORT~\cite{Maggiolino2023} was used as the baseline.
To evaluate the effectiveness of the adaptive use of appearance features, two variants were implemented: one based on the existing method~\cite{Bayar2024} and the other based on the proposed method.
In addition, two versions of Deep OC-SORT, with and without appearance features, were included for comparison.

For all methods, YOLOX~\cite{Ge2021} and OSNet~\cite{Zhou2019} were used for object detection and appearance feature extraction, respectively.
Trajectory interpolation as post-processing and camera motion compensation were not applied.
The discriminative model in the proposed method was implemented using LightGBM~\cite{Ke2017}, a gradient boosting decision tree.
The parameter $n$ in Section~\ref{ssec:variables} (vi) was set to 5.
The experiments were conducted on a PC equipped with an Intel Core i7-14700 CPU, a GeForce RTX 5070 Ti GPU, and 64 GB of RAM.

\subsection{Experimental Results}
\label{ssec:results}

\begin{figure}[ptb]
  \centering
  \begin{minipage}{\textwidth}
    \centering
    \def\fs{.42} \def\rb{8.2em}
    \begin{tabular}{@{}l@{\ }l@{\hspace{0.5em}}l@{\ }l@{\hspace{0.5em}}l@{\ }l@{}}
      \raisebox{\rb}{\makebox[0pt][l]{(a)}} & \includegraphics[scale=\fs]{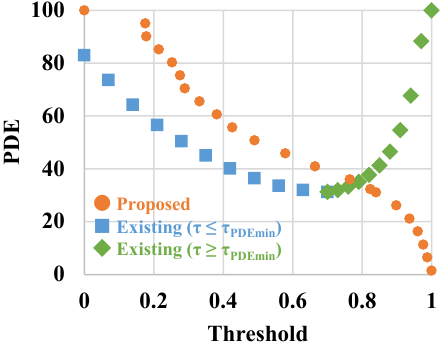} &
      \raisebox{\rb}{\makebox[0pt][l]{(b)}} & \includegraphics[scale=\fs]{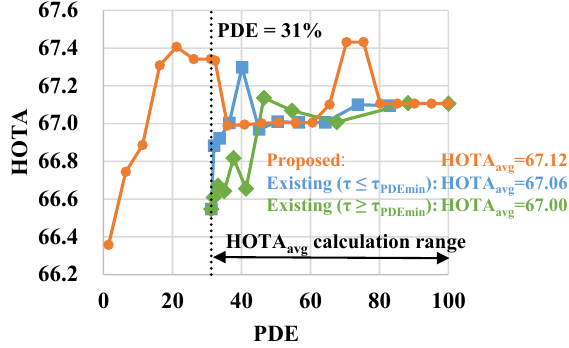} &
      \raisebox{\rb}{\makebox[0pt][l]{(c)}} & \includegraphics[scale=\fs]{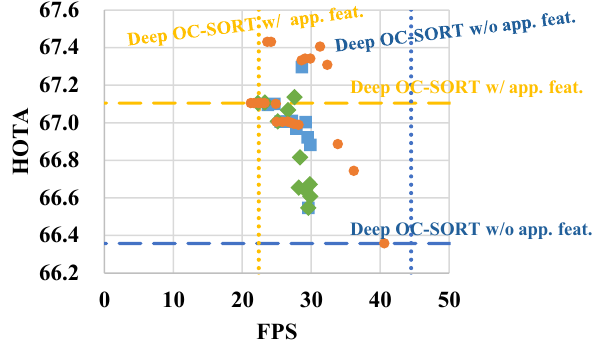}
    \end{tabular}
    \caption{Experimental results on MOT17: (a) PDE vs Threshold, (b) HOTA vs PDE, (c) HOTA vs FPS.}
    \label{fig:mot17_result}
  \end{minipage}

  \vspace{0.5em}

  \begin{minipage}{\textwidth}
    \centering
    \scriptsize
    \captionof{table}{Representative results of each method on MOT17.}
    \begin{tabular}{l||r|r|r|r|r|r|r}
      \hline
      & HOTA {$\uparrow$} & DetA {$\uparrow$} & AssA {$\uparrow$} & IDF1 {$\uparrow$} & MOTA {$\uparrow$} & PDE {$\downarrow$} & FPS {$\uparrow$} \\
      \hline
      Deep OC-SORT~\cite{Maggiolino2023} (with app. feat.) & 67.11 & 64.59 & 70.15 & 78.78 & 74.92 & 100.0 & 22.4 \\
      Deep OC-SORT~\cite{Maggiolino2023} (w/o app. feat.)  & 66.36 & 64.33 & 68.88 & 78.02 & 74.67 &   0.0 & 44.5 \\
      Existing method~\cite{Bayar2024}                     & 67.30 & 64.58 & 70.56 & 78.97 & 74.92 &  40.2 & 28.6 \\
      \textbf{Proposed method}                             & 67.31 & 64.54 & 70.63 & 78.90 & 74.86 &  16.3 & 32.3 \\
      \hline
    \end{tabular}
    \label{tab:mot17_result}
  \end{minipage}

  \vspace{1.5em}

  \begin{minipage}{\textwidth}
    \centering
    \def\fs{.42} \def\rb{8.2em}
    \begin{tabular}{@{}l@{\ }l@{\hspace{0.5em}}l@{\ }l@{\hspace{0.5em}}l@{\ }l@{}}
      \raisebox{\rb}{\makebox[0pt][l]{(a)}} & \includegraphics[scale=\fs]{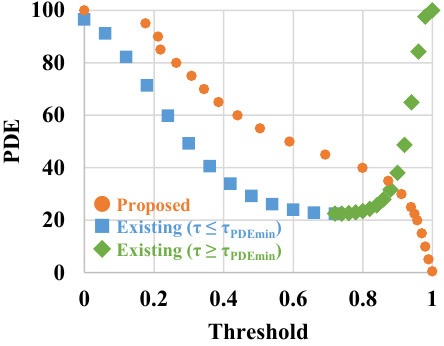} &
      \raisebox{\rb}{\makebox[0pt][l]{(b)}} & \includegraphics[scale=\fs]{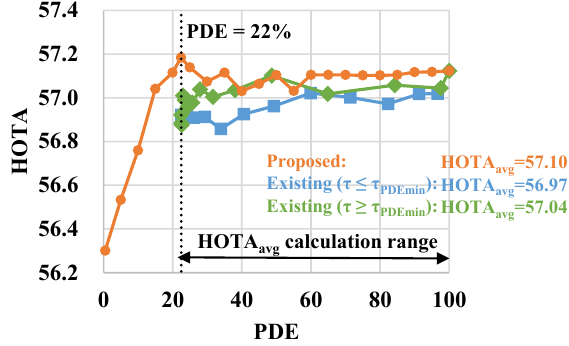} &
      \raisebox{\rb}{\makebox[0pt][l]{(c)}} & \includegraphics[scale=\fs]{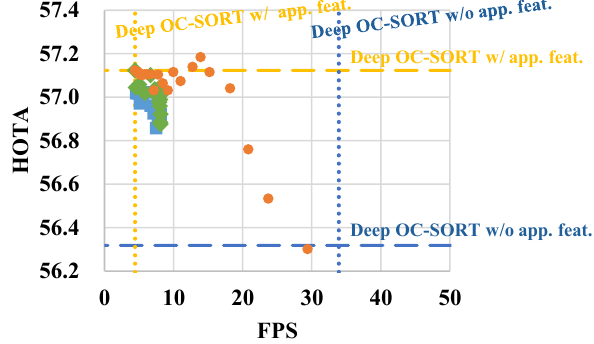}
    \end{tabular}
    \caption{Experimental results on MOT20: (a) PDE vs Threshold, (b) HOTA vs PDE, (c) HOTA vs FPS.}
    \label{fig:mot20_result}
  \end{minipage}

  \vspace{0.5em}

  \begin{minipage}{\textwidth}
    \centering
    \scriptsize
    \captionof{table}{Representative results of each method on MOT20.}
    \begin{tabular}{l||r|r|r|r|r|r|r}
      \hline
      & HOTA {$\uparrow$} & DetA {$\uparrow$} & AssA {$\uparrow$} & IDF1 {$\uparrow$} & MOTA {$\uparrow$} & PDE {$\downarrow$} & FPS {$\uparrow$} \\
      \hline
      Deep OC-SORT~\cite{Maggiolino2023} (with app. feat.) & 57.12 & 57.92 & 56.50 & 74.36 & 69.96 & 100.0 &  4.4 \\
      Deep OC-SORT~\cite{Maggiolino2023} (w/o app. feat.)  & 56.32 & 57.82 & 55.02 & 73.25 & 69.86 &   0.0 & 33.9 \\
      Existing method~\cite{Bayar2024}                     & 57.10 & 57.92 & 56.46 & 74.35 & 69.94 &  48.7 &  6.6 \\
      \textbf{Proposed method}                             & 57.18 & 57.92 & 56.62 & 74.47 & 69.94 &  22.4 & 13.9 \\
      \hline
    \end{tabular}
    \label{tab:mot20_result}
  \end{minipage}
\end{figure}

Figure~\ref{fig:mot17_result} shows the experimental results on MOT17.
The results were obtained by changing the output threshold of the discriminative model in the proposed method and by changing the IoU threshold in the existing method to vary the PDE.

\FloatBarrier

\subsubsection{Control of Appearance Feature Extraction}
As illustrated in Fig.~\ref{fig:mot17_result}~(a), the existing method exhibits a non-monotonic relationship between the threshold and PDE.
Specifically, as the threshold $\tau$ increases from 0, the PDE reaches its minimum value of 31\% at $\tau = \tau_{\mathrm{PDE}_{\mathrm{min}}} = 0.70$ and then begins to rise.
In contrast, the proposed method shows a monotonic decrease in PDE as the threshold increases.
Moreover, the proposed method achieves a lower PDE than the existing method. 
These results indicate that the proposed method enables more flexible optimization of computational cost via threshold adjustment.

\subsubsection{Accuracy--Efficiency Trade-off}
Figure~\ref{fig:mot17_result}~(b) shows the relationship between PDE and HOTA, along with the $\mathrm{HOTA}_{\mathrm{avg}}$ for each method.
As mentioned earlier, the existing method yields two possible HOTA values for a single PDE value due to its U-shaped PDE--threshold characteristic.
To account for this, we computed $\mathrm{HOTA}_{\mathrm{avg}}$ separately for the two branches of the existing method: $\tau \le \tau_{\mathrm{PDE}_{\mathrm{min}}}$ and $\tau \ge \tau_{\mathrm{PDE}_{\mathrm{min}}}$.
For a fair comparison, the evaluation range of $\mathrm{HOTA}_{\mathrm{avg}}$ was set to 31--100\%, which corresponds to the PDE range achievable by the existing method.
The results demonstrate that the proposed method achieves a higher $\mathrm{HOTA}_{\mathrm{avg}}$ than the existing method. Moreover, the proposed method maintains higher HOTA scores even in low-PDE ranges that the existing method cannot reach.
Notably, it even outperforms Deep OC-SORT with appearance features at certain operating points.
This is likely because, as shown in Fig.~\ref{fig:matrix}, there are situations in which object association fails only when appearance features are used, and the proposed method avoids using appearance features in such cases.

\subsubsection{Throughput Analysis}
Figure~\ref{fig:mot17_result}~(c) shows the relationship between FPS and HOTA, and Table~\ref{tab:mot17_result} summarizes the performance comparison among the methods.
In Table~\ref{tab:mot17_result}, for both the existing and the proposed methods, we report the results under configurations that achieve HOTA comparable to or higher than that of Deep OC-SORT with appearance features at the minimum possible PDE.
As shown in the table, although our method is not as fast as Deep OC-SORT without appearance features, it achieves 44\% higher FPS than Deep OC-SORT with appearance features and 13\% higher FPS than the existing method.
Although the LightGBM-based decision process in the proposed method is computationally more expensive than the heuristic approach used in the existing method, it still achieves an overall speedup.
This indicates that the reduction in the use of appearance features outweighs the additional overhead introduced by the LightGBM-based decision process.

\subsubsection{Generalization to Crowded Scenes (MOT20)}
Figure~\ref{fig:mot20_result} shows the experimental results on MOT20.
To evaluate the generalization capability, the discriminative model trained on the first halves of the MOT17 training sequences was applied without any additional training.
As shown in Fig.~\ref{fig:mot20_result}~(a), the proposed method exhibits a monotonic decrease in PDE, similar to that observed on MOT17. 
In terms of accuracy shown in Fig.~\ref{fig:mot20_result}~(b), it achieves higher $\mathrm{HOTA}_{\mathrm{avg}}$ (PDE = 22--100\%) than the existing method and maintains higher HOTA scores even in low-PDE regions that the existing method cannot reach.
These results demonstrate that the proposed discriminative model reduces the use of appearance features while maintaining high tracking accuracy, even when trained on a less crowded dataset like MOT17 and applied to a more crowded dataset like MOT20.
As shown in Fig.~\ref{fig:mot20_result}~(c) and Table~\ref{tab:mot20_result}, our method achieves 214\% higher FPS than Deep OC-SORT with appearance features and 109\% higher FPS than the existing method.
This speedup is more noticeable than in the MOT17 experiments.
This is likely because appearance feature extraction becomes the primary bottleneck in datasets with a large number of objects, such as MOT20.

\section{Conclusion}
\label{sec:conclusion}

In this paper, we proposed a method to improve the efficiency of TBD-based MOT by adaptively using appearance features only for objects that require them.
The method takes multiple object states as input to a decision tree-based discriminative model to estimate the necessity of
appearance features for accurate association.
The model is trained using the differences in association errors observed when appearance features are used and when they are not.
Experiments demonstrate that our method accelerates overall MOT processing while achieving accuracy comparable to or better than the existing method that adaptively uses appearance features.

Because the object states we consider can be easily modified, our method can be applied to other types of features for object association.
We plan to investigate these extensions in future work.
\bibliographystyle{splncs04}
\bibliography{refs}

\begin{thebibliography}{10}
\providecommand{\url}[1]{\texttt{#1}}
\providecommand{\urlprefix}{URL }
\providecommand{\doi}[1]{https://doi.org/#1}

\bibitem{advzemovic2026deep}
Ad{\v{z}}emovi{\'c}, M.: Deep learning-based multi-object tracking: A comprehensive survey from foundations to state-of-the-art. Vis. Comput.  \textbf{42}(9), ~368 (2026)

\bibitem{aharon2022bot}
Aharon, N., Orfaig, R., Bobrovsky, B.Z.: {BoT-SORT}: Robust associations multi-pedestrian tracking. arXiv preprint arXiv:2206.14651  (2022)

\bibitem{Bayar2024}
Bayar, E., Aker, C.: When to extract {ReID} features: A selective approach for improved multiple object tracking. arXiv preprint arXiv:2409.06617  (2024)

\bibitem{MOTA}
Bernardin, K., Stiefelhagen, R.: Evaluating multiple object tracking performance: The {CLEAR MOT} metrics. EURASIP J. Image Video Process.  \textbf{2008},  1--10 (2008)

\bibitem{Bewley2016}
Bewley, A., Ge, Z., Ott, L., Ramos, F., Upcroft, B.: Simple online and realtime tracking. In: Proc. IEEE Int. Conf. Image Process. pp. 3464--3468 (2016)

\bibitem{Cao2023}
Cao, J., Pang, J., Weng, X., Khirodkar, R., Kitani, K.: {Observation-Centric SORT}: Rethinking {SORT} for robust multi-object tracking. In: Proc. IEEE/CVF Conf. Comput. Vision Pattern Recognit. pp. 9686--9696 (2023)

\bibitem{dendorfer2021motchallenge}
Dendorfer, P., O{\v{s}}ep, A., Milan, A., Schindler, K., Cremers, D., Reid, I., Roth, S., Leal-Taix{\'e}, L.: {MOTChallenge}: A benchmark for single-camera multiple target tracking. Int. J. Comput. Vision  \textbf{129}(4),  845--881 (2021)

\bibitem{Dendorfer2020}
Dendorfer, P., Rezatofighi, H., Milan, A., Shi, J., Cremers, D., Reid, I., Roth, S., Schindler, K., Leal-Taix\'{e}, L.: {MOT20}: A benchmark for multi object tracking in crowded scenes. arXiv preprint arXiv:2003.09003  (2020)

\bibitem{Du2023}
Du, Y., Zhao, Z., Song, Y., Zhao, Y., Su, F., Gong, T., Meng, H.: {StrongSORT}: Make {DeepSORT} great again. IEEE Trans. Multimedia  \textbf{25},  8725--8737 (2023)

\bibitem{yolo11jde}
Erregue, I., Nasrollahi, K., Escalera, S.: {YOLO11-JDE}: Fast and accurate multi-object tracking with self-supervised {Re-ID}. In: Proc. IEEE/CVF Winter Conf. Appl. Comput. Vision. pp. 824--833 (2025)

\bibitem{motip}
Gao, R., Qi, J., Wang, L.: Multiple object tracking as {ID} prediction. In: Proc. IEEE/CVF Conf. Comput. Vision Pattern Recognit. pp. 27883--27893 (2025)

\bibitem{Ge2021}
Ge, Z., Liu, S., Wang, F., Li, Z., Sun, J.: {YOLOX}: Exceeding {YOLO} series in 2021. arXiv preprint arXiv:2107.08430  (2021)

\bibitem{Guo2022}
Guo, S., Wang, S., Yang, Z., Wang, L., Zhang, H., Guo, P., Gao, Y., Guo, J.: A review of deep learning-based visual multi-object tracking algorithms for autonomous driving. Appl. Sci.  \textbf{12}(21),  10741 (2022)

\bibitem{hashempoor2025fasttracker}
Hashempoor, H., Hwang, Y.D.: {FastTracker}: Real-time and accurate visual tracking. arXiv preprint arXiv:2508.14370  (2025)

\bibitem{Ke2017}
Ke, G., Meng, Q., Finley, T., Wang, T., Chen, W., Ma, W., Ye, Q., Liu, T.Y.: {LightGBM}: A highly efficient gradient boosting decision tree. In: Proc. 31st Int. Conf. Neural Inf. Process. Syst. pp. 3149--3157 (2017)

\bibitem{li2025review}
Li, S., Ren, H., Xie, X., Cao, Y.: A review of multi-object tracking in recent times. IET Comput. Vision  \textbf{19}(1),  e70010 (2025)

\bibitem{Luiten2021}
Luiten, J., O{\v{s}}ep, A., Dendorfer, P., Torr, P., Geiger, A., Leal-Taix\'{e}, L., Leibe, B.: {HOTA}: A higher order metric for evaluating multi-object tracking. Int. J. Comput. Vision  \textbf{129},  548--578 (2021)

\bibitem{Maggiolino2023}
Maggiolino, G., Ahmad, A., Cao, J., Kitani, K.: {Deep OC-SORT}: Multi-pedestrian tracking by adaptive re-identification. In: Proc. IEEE Int. Conf. Image Process. pp. 3025--3029 (2023)

\bibitem{ristani2016performance}
Ristani, E., Solera, F., Zou, R., Cucchiara, R., Tomasi, C.: Performance measures and a data set for multi-target, multi-camera tracking. In: Proc. Eur. Conf. Comput. Vision. pp. 17--35. Springer (2016)

\bibitem{jde}
Wang, Z., Zheng, L., Liu, Y., Li, Y., Wang, S.: Towards real-time multi-object tracking. In: Proc. Eur. Conf. Comput. Vision. pp. 107--122. Springer (2020)

\bibitem{Wojke2017}
Wojke, N., Bewley, A., Paulus, D.: Simple online and realtime tracking with a deep association metric. In: Proc. IEEE Int. Conf. Image Process. pp. 3645--3649 (2017)

\bibitem{motrv3}
Yu, E., Wang, T., Li, Z., Zhang, Y., Zhang, X., Tao, W.: {MOTRv3}: Release-fetch supervision for end-to-end multi-object tracking. arXiv preprint arXiv:2305.14298  (2023)

\bibitem{zhang2022bytetrack}
Zhang, Y., Sun, P., Jiang, Y., Yu, D., Weng, F., Yuan, Z., Luo, P., Liu, W., Wang, X.: {ByteTrack}: Multi-object tracking by associating every detection box. In: Proc. Eur. Conf. Comput. Vision. pp. 1--21. Springer (2022)

\bibitem{fairmot}
Zhang, Y., Wang, C., Wang, X., Zeng, W., Liu, W.: {FairMOT}: On the fairness of detection and re-identification in multiple object tracking. Int. J. Comput. Vision  \textbf{129}(11),  3069--3087 (2021)

\bibitem{Zhou2019}
Zhou, K., Yang, Y., Cavallaro, A., Xiang, T.: Omni-scale feature learning for person re-identification. In: Proc. IEEE/CVF Int. Conf. Comput. Vision. pp. 3701--3711 (2019)

\bibitem{CenterTrack}
Zhou, X., Koltun, V., Kr{\"a}henb{\"u}hl, P.: Tracking objects as points. In: Proc. Eur. Conf. Comput. Vision. pp. 474--490. Springer (2020)

\end{thebibliography}

\end{document}